\documentclass[letterpaper, 10 pt, conference]{ieeeconf}  

\IEEEoverridecommandlockouts                              

\usepackage{graphicx} 
\usepackage{amsmath} 
\usepackage{amssymb}  

\usepackage{tabularx}
\usepackage{array}

\title{\LARGE \bf
Context-Aware Failure Recovery \\ for Long-Horizon Agentic Robot Task Execution
}

\author{Gyuree Kang$^{a}$ and David Hyunchul Shim$^{a}$
\thanks{$^{a}$School of Electrical Engineering, Korea Advanced Institute of Science and Technology
        {\tt\small fingb20@gmail.com}}%
}

\begin{document}

\maketitle
\thispagestyle{empty}
\pagestyle{empty}

\begin{abstract}
Executing natural-language goals over long horizons requires robots to connect high-level task reasoning with the constraints and failures of physical execution. Existing modular systems can detect planning or execution failures, but determining whether to repair the current plan, replan, or terminate requires reasoning over the task and failure context. Any corrective action must also use parameters grounded in the current state. We present an agentic robot system that combines VLM-based task planning, symbolic plan validation, primitive action execution, and a unified failure recovery model. Planning and execution failures are represented through a common structured context and processed by the same recovery model. The model performs structured recovery prediction by combining recovery-strategy classification, corrective-action classification, and action-conditioned parameter ranking over context-dependent candidates. This allows corrective actions to use parameters that vary with the task and environment without relying on free-form generation or a fixed parameter vocabulary. On a 100-sample recovery evaluation, the proposed model achieves 87.0\% overall accuracy with 0.025\,s inference time per sample, outperforming the evaluated baseline approaches. We further validate the integrated system on a real-world mobile manipulator across three tasks, including a long-horizon multi-floor delivery task, where it recovers from both planning violations and physical execution failures.
\end{abstract}

\section{Introduction}
\label{sec:introduction}

For robots to operate effectively in everyday environments, they should understand natural-language goals and perform diverse long-horizon tasks. However, achieving this capability remains challenging for several reasons. First, in long-horizon tasks, even a single failure can prevent completion of the remaining task, making robust recovery essential. Second, the appropriate response depends on the cause of failure and the current task context, requiring the robot to reason over the instruction, environment state, robot state, and execution history. Third, any corrective behavior must be grounded in the robot's actual capabilities. A practical robotic system must therefore connect high-level semantic reasoning with grounded, state-dependent execution and recovery.

Recent LLMs and VLMs have demonstrated strong semantic reasoning capabilities for interpreting natural-language goals and generating high-level task plans, while VLA models further connect visual-language representations to physical action generation. Although recent VLAs can perform increasingly complex multi-stage tasks, adapting their learned policies to a new robot or execution stack can require additional robot-specific data and training. Separating high-level task planning from robot-specific execution provides an alternative that uses pretrained reasoning models together with existing primitive action policies.

Existing modular approaches combine language-based planning with explicit validation and execution feedback. However, detecting a failure or generating its explanation does not by itself determine whether the robot should repair the current plan, replan, or terminate. This decision depends on the task goal, current robot state, environment state, and failure context, and any corrective action must also specify the relevant objects or locations as its action parameters. Returning each failure to a generative planner can require repeated plan generation, while unconstrained generation of recovery actions and parameters can produce outputs inconsistent with the available action interface or current state. This motivates a recovery model that jointly determines the recovery strategy, corrective primitive action, and grounded parameters through structured prediction.

We propose an agentic robot system that uses pretrained VLMs for high-level task reasoning and existing primitive action policies for physical execution. The system connects task planning and action execution through a failure recovery model, forming a closed feedback loop between reasoning and physical interaction. Given an open-vocabulary goal and the current scene image, the VLM-based task planner composes high-level actions, which are mapped to the corresponding primitive action policies. Before execution, the generated plan is validated against symbolic preconditions and expected state transitions to identify planning failures. During execution, perception errors, motion-planning failures, and unexpected action outcomes are captured with the relevant task and failure context. Both planning and execution failures are passed to the same recovery model, which determines how to continue and invokes the task planner when replanning is selected.

The recovery model reasons over the task goal, robot and environment states, execution history, failed action, and error message to determine a recovery strategy among replanning, repair, and termination. Replanning regenerates the high-level plan when the current plan is no longer executable or a target parameter should be revised, whereas repair preserves the current plan and inserts a corrective bridging action when the failure can be resolved locally. The model combines strategy and corrective action classification with action-conditioned parameter ranking, structuring recovery prediction according to the robot’s action interface. When repair is selected, the ranking module selects the required object, location, or floor from context-dependent candidates. This formulation supports open-vocabulary parameters within a fixed primitive action set, without requiring free-form generation of the recovery output.

Our contributions are threefold:
\begin{itemize}
\item A closed-loop agentic robot system that unifies planning- and execution-stage failures through a shared recovery interface, rather than relying on separate task-specific recovery mechanisms.

\item A structured recovery formulation that explicitly decomposes failure recovery into strategy selection, corrective-action prediction, and action-conditioned open-vocabulary parameter grounding, enabling repair, replanning, and termination to be selected within a unified model.

\item Quantitative evaluation of the recovery model against alternative recovery approaches, together with real-world evaluation of the integrated system on a mobile manipulator across three tasks, including a long-horizon multi-floor delivery task.
\end{itemize}

\section{Related Work}
\label{sec:related_work}

\subsection{Language-Guided and Modular Robot Planning}

Language-guided robot planning connects the semantic knowledge of foundation models with executable robot behaviors. SayCan grounds language-based action selection through robot affordances~\cite{saycan}, while Inner Monologue incorporates observations and execution feedback into planning~\cite{innermonologue}. 
Code as Policies generates robot programs that compose perception and control functions~\cite{codeaspolicies}. These approaches demonstrate how language reasoning can coordinate existing robot capabilities through explicit execution interfaces. In parallel, recent VLA models such as \(\pi_{0.5}\) demonstrate long-horizon manipulation by hierarchically predicting semantic subtasks and low-level actions, enabling multi-stage tasks in novel environments~\cite{intelligence2025pi_}.

Symbolic and task-and-motion planning provide complementary mechanisms for enforcing execution constraints. LLM+P translates language descriptions into symbolic planning problems~\cite{liu2023llm}, and AutoTAMP uses LLMs to translate task specifications and check errors within a task-and-motion planning pipeline~\cite{autotamp}. VLM-TAMP generates intermediate subgoals to guide geometrically grounded planning and requests replanning when refinement fails~\cite{vlmtamp}. Our system instead separates high-level task reasoning from robot-specific primitive execution and focuses on learned recovery from both planning and execution failures through a shared recovery interface.

\subsection{Feedback, Refinement, and Failure Recovery}

Feedback-based approaches improve robot planning by revising plans or behaviors when failures occur. ISR-LLM iteratively refines plans using validator feedback~\cite{isrllm}. REFLECT summarizes robot experiences to explain failures and guide correction~\cite{reflect}, while CoPAL and REPLAN use language-based reasoning and feedback for corrective planning~\cite{Joublin2023,Skreta2024}. 
DoReMi monitors constraints to detect plan-execution misalignment and trigger recovery~\cite{doremi}, and LLM3 incorporates motion-failure reasoning into task and motion planning~\cite{llm3}. CAPE generates corrective actions from precondition errors using LLM feedback~\cite{raman2024cape}, while COME-robot uses closed-loop execution feedback for failure tracing and replanning in open-vocabulary mobile manipulation~\cite{zhi2025closed}.

In contrast, our formulation does not directly generate a correction or regenerate a plan from failure feedback. It first determines whether the failure requires local repair, replanning, or termination; local repair is then decomposed into corrective-action prediction and candidate-based parameter grounding. This separation constrains recovery to the robot's executable primitive-action interface while supporting open-vocabulary parameters. 

\begin{figure*}[t]
    \centering
    \includegraphics[width=0.9\textwidth]{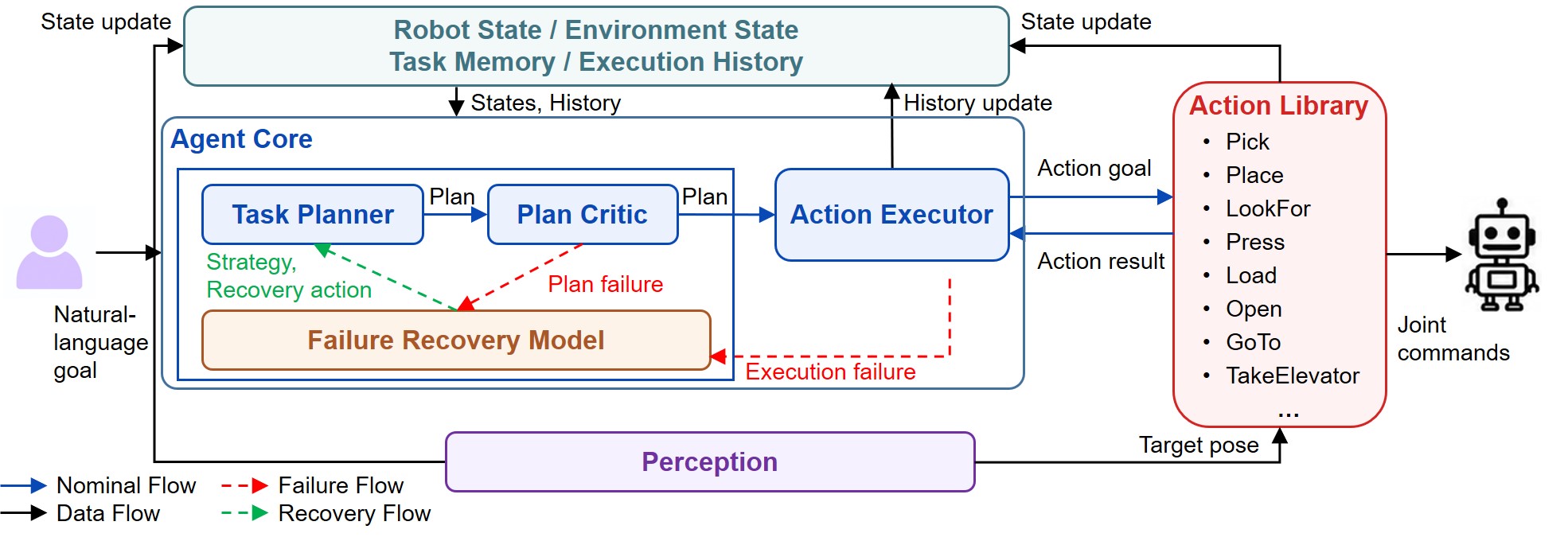}
    \caption{Agentic robot system architecture. The Task Planner generates high-level actions, the Plan Critic checks symbolic applicability, and the Action Executor invokes primitive action policies. Planning and execution failures are routed to the same recovery module, which feeds corrective decisions back into the task execution loop.}
    \label{fig:system_overview}
\end{figure*}

\section{Methodology}
\label{sec:method}

\subsection{Agentic Robot System Architecture}
\label{sec:system_overview}

The system consists of three main modules: a High-Level Task Planner, Action Executor, and Failure Recovery Model, as shown in Fig.~\ref{fig:system_overview}. Given a natural-language goal and the current scene image, the High-Level Task Planner generates a high-level action plan using a pretrained VLM. The planner is used without robot-specific fine-tuning to preserve its general semantic and visual reasoning capabilities, while robot-specific execution is handled by existing primitive action policies. Before execution, the Plan Critic checks the generated actions against symbolic preconditions and expected state transitions to identify violations of the robot's constraints. If no failure is detected, the Action Executor maps each action to the corresponding primitive action policy and handles perception, geometry, motion planning, and control for physical execution. Robot and environment states and execution history are updated throughout the task based on perception and execution outcomes.

The Failure Recovery Model connects planning and execution through two feedback loops and selects repair, replan, or terminate based on the task and failure context. In the planning loop, failures identified by the Plan Critic are passed to the recovery model with the symbolic state at the failed step. In the execution loop, execution failures and unexpected action outcomes are passed with the updated robot and environment states. Both loops use the same recovery model with the corresponding failure context. Repair inserts a corrective action while preserving the current plan, whereas replan invokes the VLM-based planner when the current plan is no longer executable or a target parameter needs to be revised.

\subsection{High-Level Task Planner}
\label{sec:task_planning}

\subsubsection{VLM-based Task Planning}

Let $g$ denote the natural-language goal, $s_t$ the symbolic robot state, $E_t$ the environment information, and $H_t$ the execution history. The robot state captures information such as its location and floor, hand occupancy, and relevant object states, while the environment information includes known locations, floor connectivity, and relevant entities. Given this context, the available primitive actions, and the current scene image, the VLM-based planner generates a high-level action plan. During replanning, the previous plan and failure context, including the error message, are additionally provided. We use GPT-5.5~\cite{openai2026gpt55systemcard} as the VLM-based task planner.

The VLM-based planner first generates language-level action steps, which are mapped to symbolic primitive actions,
\begin{equation}
    \pi=[u_1,\ldots,u_N],\qquad
    u_i=\alpha_i(o_i),\quad \alpha_i\in\mathcal{A},
    \label{eq:plan}
\end{equation}
where $\mathcal{A}$ is the robot's primitive action set and $o_i$ denotes the corresponding action parameters. The primitive actions include navigation and manipulation behaviors such as \texttt{GoTo}, \texttt{TakeElevator}, \texttt{LookFor}, \texttt{Pick}, \texttt{Place}, and \texttt{Open}. Their parameters specify the entities required for execution, such as an object, location, or floor. For example, \texttt{GoTo(kitchen)} specifies a target location, \texttt{TakeElevator(2)} specifies a target floor, and \texttt{Pick(cup)} specifies a target object. Action names and parameter types are checked against the primitive action interface.

Each primitive action $\alpha$ is defined by a precondition function $\mathrm{Pre}_{\alpha}$ and an effect function $\mathrm{Eff}_{\alpha}$. The precondition represents the symbolic conditions required for execution:
\begin{equation}
\mathrm{Pre}_{\alpha}(s,o)
=\bigwedge_{\psi\in\mathcal{P}_{\alpha}}\psi(s,o).
\label{eq:precondition}
\end{equation}
Here, $\mathcal{P}_{\alpha}$ is the set of precondition predicates for action $\alpha$, and each $\psi(s,o)$ evaluates a required symbolic condition for state $s$ and action parameters $o$. The effect function $\mathrm{Eff}_{\alpha}(s,o)$ represents the expected state transition after successful execution. For example, \texttt{Pick(obj)} requires the object to be visible and reachable with an empty hand, and its effect updates the object state to held. This PDDL-style representation defines the symbolic conditions and expected state transitions of the robot's primitive actions, while their perception, motion planning, and control remain encapsulated in the corresponding primitive action policies.

\subsubsection{Plan Critic}
\label{sec:plan_critic}
The Plan Critic validates the generated plan through symbolic rollout. Starting from $s_0^{\mathrm{sim}}=s_t$, it checks the symbolic preconditions of each action and applies its expected state transition:
\begin{equation}
\begin{aligned}
    b_i&=\mathrm{Pre}_{\alpha_i}(s_{i-1}^{\mathrm{sim}},o_i),\\
    s_i^{\mathrm{sim}}&=\mathrm{Eff}_{\alpha_i}(s_{i-1}^{\mathrm{sim}},o_i)
    \quad\text{if }b_i=1.
\end{aligned}
    \label{eq:rollout}
\end{equation}
The updated state is used to validate the subsequent action, allowing the effects of earlier actions to determine whether later actions remain applicable. If all preconditions are satisfied, the validated plan is forwarded to the Action Executor.

If a precondition is violated, the rollout stops at the first invalid action. The Plan Critic reports the failed step, the specific action, the simulated state just before the failure, and an error message describing the violated precondition.
This information identifies the planning failure and provides the recovery model with the context required to correct the plan.
Therefore, Plan Critic validates symbolic consistency with the robot's modeled constraints, while physical feasibility is handled by the Action Executor. Revised plans and corrective actions are revalidated before execution.

\begin{figure*}[t]
    \centering
    \includegraphics[width=0.8\textwidth]{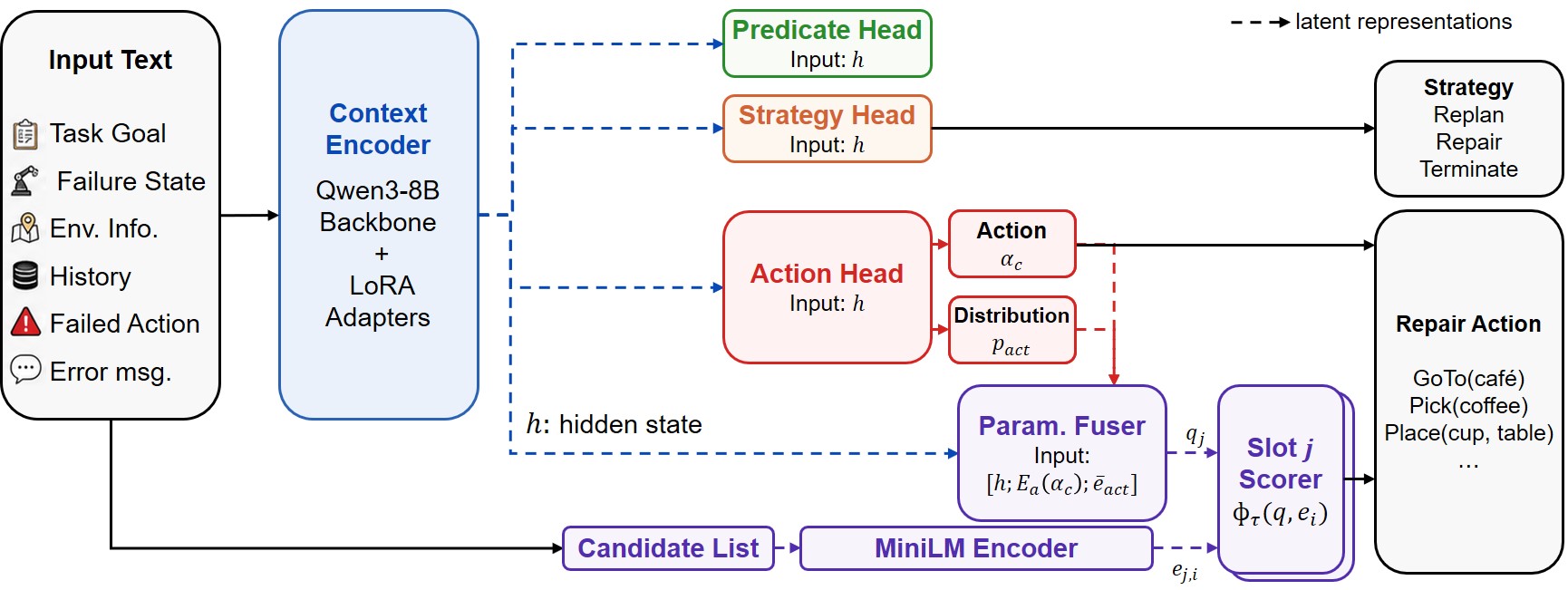}
    \caption{Failure recovery model architecture. Strategy and corrective-action prediction share a failure-context representation, while action-conditioned ranking selects grounded parameters from context-dependent candidates.}
    \label{fig:recovery_model}
\end{figure*}

\subsection{Action Execution}
\label{sec:action_execution}

The Action Executor receives the validated high-level plan and maps each action, together with its parameters, to the corresponding primitive action policy. Each primitive action policy encapsulates the perception, geometry, motion planning, and control required for physical execution, allowing the High-Level Task Planner to operate independently of their internal implementations.

After each primitive action, the Action Executor updates the robot and environment states based on the observed execution outcome. Successful execution advances the plan using the updated state, whereas failures in perception, motion planning, or physical execution are reported with the failed action and an error message. An execution failure is also identified when the observed outcome is inconsistent with the expected state transition.

The resulting execution failure, together with the updated robot and environment states and execution history, is passed to the Failure Recovery Model. This feedback enables subsequent recovery decisions to reflect the current physical state rather than relying only on the expected symbolic state.

\subsection{Failure Recovery}
\label{sec:failure_recovery}

\subsubsection{Problem Formulation}
\label{sec:recovery_problem}

Failure recovery determines how to continue a task when a generated plan violates symbolic preconditions or an action fails during execution. The recovery decision must account for both the failure and the task context. Both planning and execution failures are represented by
\begin{equation}
x_f=(g,s_f,E_t,H_t,u_f,e_f),
\label{eq:failure_context}
\end{equation}
where $g$ is the task goal, $E_t$ is the environment information, $H_t$ is the execution history, $u_f$ is the failed action, and $e_f$ is the error message. The failure state $s_f$ is defined as
\begin{equation}
s_f=
\begin{cases}
s_{k-1}^{\mathrm{sim}}, & \text{planning failure at step }k,\\
s_t^{\mathrm{obs}}, & \text{execution failure},
\end{cases}
\label{eq:failure_state}
\end{equation}
where $s_{k-1}^{\mathrm{sim}}$ is the simulated symbolic state immediately before the failed step, and $s_t^{\mathrm{obs}}$ is the observed state at execution failure. This common input structure allows the same recovery model to process both planning and execution failures using the corresponding state and failure context.

Given $x_f$, the recovery model predicts a strategy from \texttt{repair}, \texttt{replan}, and \texttt{terminate}. When \texttt{repair} is selected, it also predicts a corrective primitive action and the grounded parameters required for execution. The recovery problem is therefore formulated as structured prediction of the strategy and, when needed, the corrective action and its parameters. 

\subsubsection{Recovery Model Architecture}
\label{sec:recovery_model}

The recovery model in Fig.~\ref{fig:recovery_model} uses a shared context encoder for strategy and corrective action classification, action-conditioned parameter ranking, and auxiliary predicate supervision. This design allows all prediction modules to use the same failure representation while avoiding redundant encoding.

The failure context $x_f$ is encoded using Qwen3-8B~\cite{yang2025qwen3} with LoRA adaptation~\cite{hu2021lora}. The pretrained backbone remains frozen, while the adapters and prediction modules are trained. The final-layer token representations are aggregated through masked average pooling to obtain the shared failure representation:
\begin{equation}
h=\frac{\sum_{l=1}^{L}m_lh_l^{\mathrm{tok}}}
{\sum_{l=1}^{L}m_l},
\label{eq:pooled_context}
\end{equation}
where $L$ is the input sequence length, $h_l^{\mathrm{tok}}$ is the final-layer representation of token $l$, and $m_l$ is its attention mask. The resulting representation $h$ is shared by the strategy, action, and predicate heads and is also used to construct the parameter query described in the next subsection.

The strategy head uses $h$ to select \texttt{repair}, \texttt{replan}, or \texttt{terminate}. \texttt{Repair} preserves the current plan by inserting a corrective primitive action before the affected step to restore the condition required for execution. \texttt{Replan} invokes the VLM-based planner when local correction is insufficient or a target parameter in the plan needs to be revised, while \texttt{terminate} stops execution when task continuation is unnecessary or infeasible. When \texttt{repair} is selected, the action head predicts a corrective primitive action from 20 primitive action classes. The corresponding strategy and action distributions are given by
\begin{equation}
p_{\mathrm{str}}=\operatorname{softmax}(f_{\mathrm{str}}(h)), \quad
p_{\mathrm{act}}=\operatorname{softmax}(f_{\mathrm{act}}(h)),
\label{eq:strategy_action_distributions}
\end{equation}
where $f_{\mathrm{str}}$ and $f_{\mathrm{act}}$ denote the strategy and action prediction heads, respectively. Both heads consist of a two-layer feature transformation followed by a linear classifier.

The predicate head provides auxiliary supervision that encourages the shared representation $h$ to encode symbolic failure conditions and is not directly used to determine the recovery behavior. It predicts the failure predicate that best matches the current context from 23 predicate classes, including missing visibility, insufficient proximity, an occupied hand, plan failure, and incorrect parameter. The predicate head is implemented as a lightweight two-layer MLP followed by softmax prediction.

\subsubsection{Open-Vocabulary Parameter Grounding}
\label{sec:param_grounding}

Unlike corrective actions selected from a fixed primitive action set, their parameters vary with the task, environment, and robot state. Therefore, candidates are extracted from past action parameters in the execution history and entities available in the robot and environment states, and organized into three types: object, place, and floor. A slot denotes a position for an action parameter, and each primitive action has at most two slots. 

Let $\alpha_c$ denote the corrective action used to condition parameter grounding. During training, $\alpha_c$ is the reference corrective action; during inference, it is the action predicted by the action head.
Let $\tau(\alpha,j)$ denote the parameter type required at slot $j$ of action $\alpha$. 
For each required slot $j$, the extracted candidates of type $\tau(\alpha_c,j)$ form the set $C_j=\{c_{j,1},\ldots,c_{j,n_j}\}$, where $c_{j,i}$ denotes the $i$-th candidate and $n_j$ is the number of available candidates. 
The model ranks these candidates rather than selecting parameters from a fixed output vocabulary.

We use a frozen MiniLM text encoder~\cite{wang2020minilm} to encode each candidate name $c_{j,i}$. Its output is linearly projected to match the query dimension, yielding the candidate representation $e_{j,i}$ for slot $j$.

The parameter query combines the shared failure-context representation $h$, an embedding of the corrective action, and the action distribution $p_{\mathrm{act}}$. The action distribution is linearly projected into an embedding $\bar{e}_{\mathrm{act}}$. For each slot $j$, the query is computed as
\begin{equation}
q_j=g_{\eta}([h;E_a(\alpha_c);\bar{e}_{\mathrm{act}}])
+e_j^{\mathrm{slot}}.
\label{eq:param_query}
\end{equation}
Here, $E_a(\alpha_c)$ is the embedding of the conditioning action $\alpha_c$. The query network $g_{\eta}$ fuses the concatenated inputs, while the trainable slot embedding $e_j^{\mathrm{slot}}$ distinguishes the query for each slot. The action embedding identifies the selected action, while the projected distribution incorporates information about the action head's uncertainty. The query network $g_{\eta}$ is implemented as a two-layer MLP.

For each candidate $c_{j,i}$, the score $\rho_{j,i}$ is computed from its representation and the slot query using a scorer for the required parameter type:
\begin{equation}
\rho_{j,i}=\phi_{\tau(\alpha_c,j)}
\left([q_j;e_{j,i};q_j\odot e_{j,i};|q_j-e_{j,i}|]\right).
\label{eq:param_score}
\end{equation}
Here, the scorer input combines the slot query and candidate representation through concatenation, element-wise product $\odot$, and absolute difference. $\phi_{\tau(\alpha_c,j)}$ is the scorer associated with the parameter type required by action $\alpha_c$ at slot $j$.

Invalid padded entries are masked to obtain the scores $\tilde{\rho}_{j,i}$, and the highest-scoring valid candidate is selected for each required slot. The selected parameters are combined with the predicted corrective action to form the corrective primitive action for execution.

\subsubsection{Joint Training Objective}
\label{sec:training_objective}

The model is trained with predicate, strategy, action, and parameter losses. Predicate and strategy labels supervise the annotated failure contexts, while action and parameter losses apply to reference repair cases:
\begin{equation}
\begin{aligned}
    \mathcal{L}={}&\lambda_{\mathrm{pred}}\mathcal{L}_{\mathrm{pred}}
    +\lambda_{\mathrm{str}}\mathcal{L}_{\mathrm{str}}\\
    &+\mathbb{I}[y_{\mathrm{str}}=\texttt{repair}]
    \left(\lambda_{\mathrm{act}}\mathcal{L}_{\mathrm{act}}
    +\sum_j\beta_j\mathcal{L}_{\mathrm{prm},j}\right).
\end{aligned}
    \label{eq:total_loss}
\end{equation}
Predicate, strategy, and action prediction use cross-entropy. For each required parameter slot with reference index $y_j$, the loss combines candidate classification with hardest-negative margin ranking:
\begin{equation}
\begin{aligned}
    \mathcal{L}_{\mathrm{prm},j}={}&\operatorname{CE}(\tilde{\rho}_j,y_j)\\
    &+\lambda_{\mathrm{rank}}\max\left(0,\gamma-\tilde{\rho}_{j,y_j}
    +\max_{i\in\mathcal{N}_j}\tilde{\rho}_{j,i}\right).
\end{aligned}
    \label{eq:param_loss}
\end{equation}
Here, $\mathcal{N}_j$ contains valid non-reference candidates. The margin term is used when such candidates exist. Candidate classification selects the reference parameter, while the margin objective separates it from the strongest competing candidate. Training jointly updates the LoRA adapters and recovery prediction modules through the shared context representation.

\section{Experiments}
\label{sec:experiments}

\subsection{Failure-Recovery Data Generation}
\label{sec:data_generation}

The dataset combines symbolic simulation in home, university building, and warehouse environments with real-robot failure cases. Planning and execution failures are collected during long-horizon tasks, with each sample containing the task and failure context defined in equation~\eqref{eq:failure_context}. 
Recovery labels were assigned and manually verified according to predefined annotation rules based on action preconditions, failure causes, and task continuation requirements.
To promote broad coverage across environments and failure–recovery patterns, we constructed a held-out evaluation pool using per-environment quotas and round-robin sampling over available combinations of failed actions, corrective actions, and failure predicates. Within each environment, the selected samples were shuffled using a fixed random seed of 42 and allocated to the validation and test sets according to predefined quotas. This resulted in 200 validation and 100 test samples, while the remaining 10,139 samples were used for training. The test set comprises 51 \texttt{repair}, 40 \texttt{replan}, and 9 \texttt{terminate} samples.

\begin{table*}[t]
    \caption{Recovery accuracy and average inference time on the test set.}
    \label{tab:recovery_results}
    \centering
    \setlength{\tabcolsep}{10pt}
    \begin{tabular}{lrrrrr}
        \hline
        Method & Overall & Strategy & Action & Parameter & Time [s/sample]\\
        \hline
        Graph-based Recovery & 52.0 & 57.0 & 70.6 & 74.5 & \textbf{0.0004}\\
        GPT-5.5 API & 57.0 & 69.0 & 72.5 & 86.3 & 6.05\\
        Fine-Tuned Qwen3-8B & 70.0 & 78.0 & 80.4 & 76.5 & 0.277\\
        W/o predicate supervision & 80.0 & 87.0 & 88.2 & 84.3 & 0.024\\
        \textbf{Proposed} & \textbf{87.0} & \textbf{89.0} & \textbf{96.1} & \textbf{96.1} & 0.025\\
        \hline
    \end{tabular}
\end{table*}

\subsection{Baselines and Evaluation}
\label{sec:recovery_benchmark}

We compare five recovery formulations using the same test contexts, reference decisions, and supplied parameter candidates:

\begin{itemize}
\item \textbf{Graph-based Recovery}: a symbolic recovery planner that searches for a feasible local recovery sequence from the failure state using action preconditions and environment connectivity. If a valid sequence is found, it selects \texttt{repair} and returns the first action and its parameters; otherwise, it selects \texttt{replan}.
\item \textbf{GPT-5.5 API}: a zero-shot LLM baseline that receives the same failure context and candidate sets and directly predicts the recovery strategy, corrective action, and parameters without additional training.
\item \textbf{Fine-Tuned Qwen3-8B}: a LoRA-adapted baseline that receives the same failure context and directly generates the complete recovery output, including the strategy, corrective action, and parameters. 
\item \textbf{Without predicate supervision}: structured recovery prediction through strategy and action classification with action-conditioned parameter ranking, without auxiliary predicate supervision.
\item \textbf{Proposed}: the same model with auxiliary predicate supervision added during training.
\end{itemize}
The learned models use the same training partition. We evaluate strategy, corrective-action, parameter, and overall recovery accuracy on the held-out test set, with local inference performed on an NVIDIA DGX Spark. 
Strategy accuracy (\%) is computed over all test samples, while corrective-action and parameter accuracies (\%) are computed over reference \texttt{repair} cases, with each parameter evaluated only when required. Overall recovery accuracy (\%) requires the correct strategy and, for repair cases, the correct action and all required parameters.

\subsection{Implementation and Robot Platform}
\label{sec:implementation}

Training and inference use bfloat16 precision with a maximum context length of 512 tokens. LoRA is applied to the attention query, key, value, and output projections with rank 8, scaling factor 16, and dropout 0.05. Training uses AdamW for five epochs with batch size 4 and learning rate $2\times10^{-5}$. Predicate, strategy, action, and first-slot parameter losses have weight 1.0. The second-slot parameter loss has weight 0.3. The ranking margin is 0.2 and its loss weight is 1.0.

Real-robot experiments were conducted on a mobile manipulator consisting of an AgileX Ranger Mini 3.0 mobile base, a Kinova Gen3 7-DoF manipulator, and a ROBOTIS RH-P12-RN gripper. Robot-side modules provide perception, navigation, manipulation, and motion control.

\section{Results}
\label{sec:results}

\subsection{Recovery Accuracy and Inference Time}
\label{sec:recovery_results}

Table~\ref{tab:recovery_results} shows that the proposed model achieves the highest accuracy across all reported prediction components. Its overall recovery accuracy reaches 87.0\%, compared with 70.0\% for fine-tuned direct generation and 80.0\% for the structured baseline.

\textbf{Context-aware strategy selection.}
Recovery strategy selection requires considering the broader task context rather than responding only to the immediate failure. In cases such as \texttt{Approach(crayon)} reporting missing visibility after the \texttt{crayon} has already been stored in the robot's container, the appropriate decision is \texttt{replan}. Graph-based Recovery and GPT-5.5 instead select \texttt{repair} with \texttt{LookFor(crayon)}, while Fine-Tuned Qwen3-8B and the structured baseline select \texttt{repair} with \texttt{Approach(crayon)}. The proposed model selects \texttt{replan}, reflecting the task objective together with the execution history and current state rather than focusing only on the local failure.

\textbf{Context-aware parameter grounding.}
Correct recovery also requires selecting parameters that are consistent with the failed action and the unmet condition, rather than relying only on the predicted corrective action class. In cases such as \texttt{Place(tape, desk)} failing because the desk is not nearby while the robot holds the tape, both fine-tuned direct generation and the proposed model predict \texttt{Approach} as the corrective action. However, direct generation selects \texttt{Approach(tape)}, suggesting that it associates the corrective action with the salient object involved in the failed manipulation rather than with the entity responsible for the unmet condition. In contrast, the proposed model selects \texttt{Approach(desk)}, grounding the recovery to the placement target whose proximity is required for successful execution.

The improvement from 70.0\% with fine-tuned direct generation to 80.0\% with the structured baseline supports the proposed decomposition into strategy and action classification with candidate-based parameter grounding. Auxiliary predicate supervision further increases recovery accuracy to 87.0\%, indicating that symbolic failure conditions provide useful additional supervision.

The proposed model also maintains low inference latency, requiring 0.025\,s per sample, compared with 0.277\,s for fine-tuned direct generation and 6.05\,s for the API baseline. The structured baseline has a comparable latency of 0.024\,s but lower recovery accuracy, while the graph-based method is fastest at 0.0004\,s but achieves only 52.0\% accuracy. Overall, the proposed model achieves the best recovery accuracy while retaining low inference latency.

\begin{figure*}[t]
    \centering
    \includegraphics[width=0.95\textwidth]{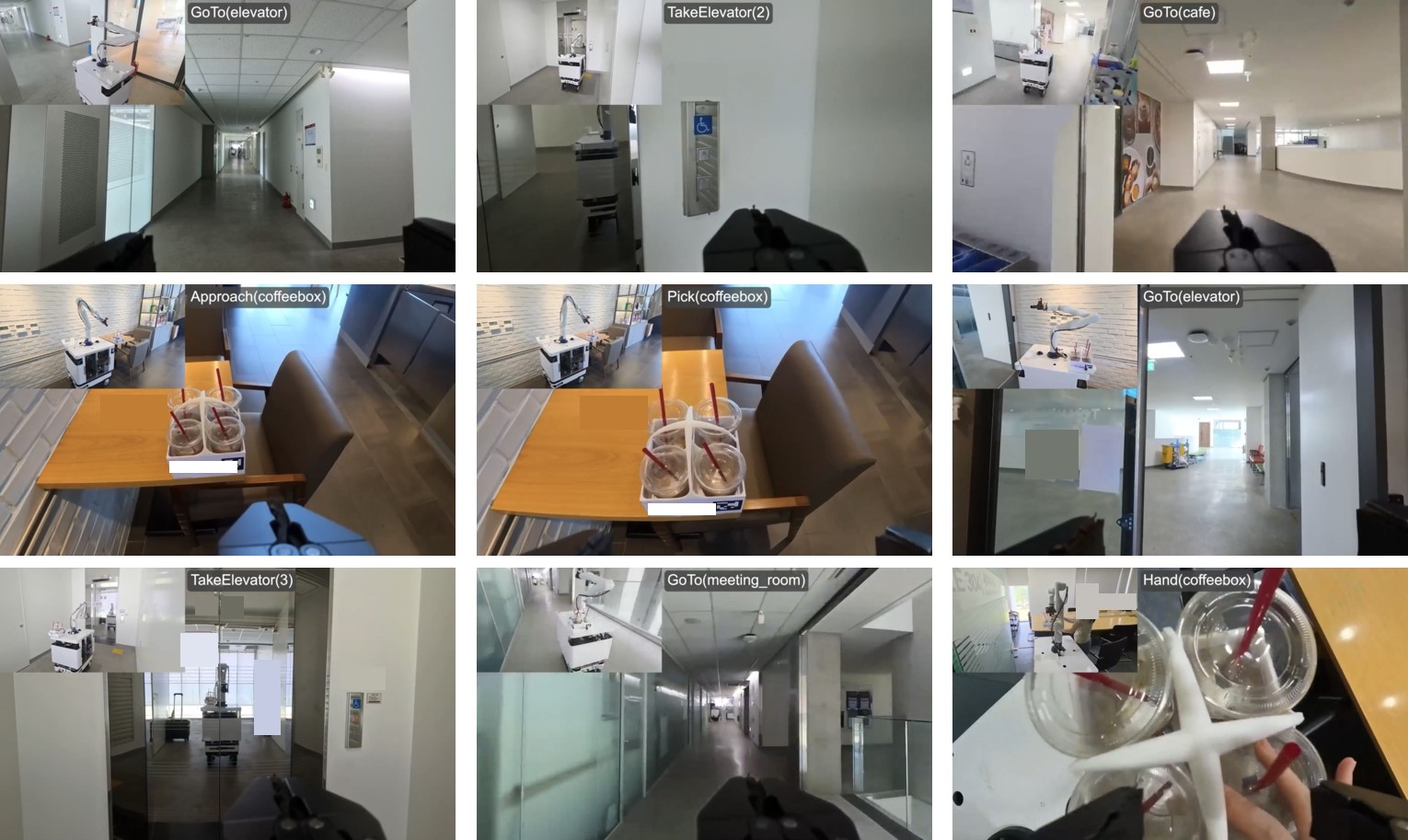}
    \caption{Successful multi-floor coffee delivery on the mobile manipulator. The robot reaches the cafe, acquires and stores the coffee box, returns to the destination floor, and completes handover. During execution, the recovery model resolves a failed grasp with \texttt{Approach(coffeebox)}, allowing the grasp and remaining delivery plan to continue.}
    \label{fig:coffee_delivery}
\end{figure*}

\subsection{Real-Robot Recovery in an Unseen Environment}
\label{sec:real_robot_demo}

We evaluated the integrated system on three real-robot tasks in a physical environment not encountered during recovery-model training. Task 1 required picking and loading an object in a meeting room, Task 2 required navigation to a destination on a different floor, and Task 3 required retrieving a coffee from a cafe on the second floor and delivering it to a user in a meeting room on the third floor. The instructions and target objects were also unseen during recovery-model training.

\textbf{Planning-stage recovery.}
Across the 42 task planning attempts, a total of 60 plan recovery attempts were triggered by symbolic precondition violations detected by the Plan Critic. The recovery model successfully resolved the corresponding planning errors in 59 out of 60 cases (98.3\%), as detailed in Table II. In the single failed instance involving an elevator proximity violation, the model selected replan but VLM planner generated a revised plan that retained the same condition error. However, this violation was subsequently corrected in the immediate follow-up recovery step, ultimately allowing all 42 initial plans (7 for Task 1, 8 for Task 2, and 27 for Task 3) to pass symbolic validation after recovery (42/42, 100\%). The inserted recovery actions included object search, gripper-state correction, and navigation to the elevator. Although four generated plans contained redundant navigation or search actions, they satisfied the modeled symbolic constraints and were counted as successful plan-validation outcomes.

\textbf{Execution-stage recovery.}
Because all plans had already been validated against the robot configuration and symbolic execution constraints, failures involving action applicability, floor connectivity, hand occupancy, and other modeled preconditions were largely corrected before execution. Table~\ref{tab:real_recovery} therefore reflects failures that actually occurred on the robot, which were dominated by motion and control issues rather than being evenly distributed across recovery categories. The recovery model selected the correct response in 28 of 30 cases (93.3\%). Most remaining failures arose from physical conditions not fully captured by symbolic validation, including inverse-kinematics failure, Cartesian motion-planning failure, and control timeout, often due to an unsuitable relative pose between the robot and the target object.
The model selected \texttt{Approach(\textit{\{object\}})} in such cases to reposition the robot before retrying manipulation, producing 24/26 correct responses. Object-search and elevator-proximity failures were resolved by \texttt{GoTo(\{place\})} and \texttt{GoTo(elevator)}, respectively. When local correction was insufficient, such as a delivery-target search failure, the model selected replan.

Fig.~\ref{fig:coffee_delivery} shows a demonstration of Task 3, which exercises the complete planning, execution, and recovery pipeline. The successful multi-floor delivery demonstrates the end-to-end integration of the unified recovery interface across planning-stage symbolic violations and physical execution failures involving navigation, perception, motion planning, and control.

\begin{table}[t]
\centering
\caption{Recovery accuracy in the real-robot experiments.}
\label{tab:real_recovery}
\small
\setlength{\tabcolsep}{5pt}
\renewcommand{\arraystretch}{1.08}

\begin{tabularx}{\columnwidth}{
@{}
>{\raggedright\arraybackslash}X
>{\centering\arraybackslash}p{0.25\columnwidth}
@{}
}
\hline
\textbf{Failure condition} &
\textbf{Correct/Total} \\
\hline

\multicolumn{2}{@{}l}{\textit{Planning-stage recovery}} \\
Redundant unloading      & 27 / 27 \\
Elevator proximity violations & 22 / 23 \\
Incorrect floor          & 7 / 7 \\
Incorrect plan           & 2 / 2 \\
Object not visible       & 1 / 1 \\
\textbf{Planning overall} & \textbf{59 / 60} \\

\hline

\multicolumn{2}{@{}l}{\textit{Execution-stage recovery}} \\
Motion/control failure        & 24 / 26 \\
Elevator approach failure     & 2 / 2 \\
Object search at current place & 1 / 1 \\
Delivery-target search failure & 1 / 1 \\
\textbf{Execution overall}    & \textbf{28 / 30} \\
\hline

\end{tabularx}
\end{table}

\section{Conclusion}
\label{sec:conclusion}

We presented an agentic robot system that integrates VLM-based task planning, symbolic validation, primitive action execution, and learned failure recovery within a unified framework. By combining task-level context with structured recovery decisions, the system can address both planning and execution failures while maintaining consistency with the ongoing task. The proposed recovery model achieved 87.0\% overall accuracy, and its effectiveness at the system level was further demonstrated through real-robot experiments across three tasks, where validated plans were successfully executed despite planning and execution failures.
However, several limitations remain. Corrective actions are restricted to a predefined set of robot primitives, recovery depends on the quality of the provided state and failure information, and parameter grounding is limited by the candidates extracted from the available context. Future work will focus on expanding the recovery action space and improving robustness to imperfect context and parameter candidates.

\bibliographystyle{IEEEtran}
\bibliography{citations}

\end{document}